\documentclass[letterpaper]{article} 
\usepackage{aaai2027}  
\usepackage[hyphens]{url}  
\usepackage{graphicx} 
\usepackage{natbib}  
\usepackage{caption} 
\usepackage{algorithm}
\usepackage{algorithmic}

\usepackage{newfloat}
\usepackage{listings}
\DeclareCaptionStyle{ruled}{labelfont=normalfont,labelsep=colon,strut=off} 
\floatstyle{ruled}
\newfloat{listing}{tb}{lst}{}
\floatname{listing}{Listing}

\usepackage{booktabs}

\usepackage{amsmath,amsfonts}
\usepackage{multirow}
\title{Hierarchical Text-mapped Visual Outlier Exposure for Open-Set Generative Model Attribution}

\author{
    Shuai Tang\textsuperscript{\rm 1}\equalcontrib,
    Leyao Zhu\textsuperscript{\rm 1}\equalcontrib,
    Peisong He\textsuperscript{\rm 1}\corresponding,
    Haoliang Li\textsuperscript{\rm 2},
    Hao Ren\textsuperscript{\rm 1},
    Yinjie Lei\textsuperscript{\rm 1}
}
\affiliations{
    \textsuperscript{\rm 1}Sichuan University\\

    \textsuperscript{\rm 2}City University of Hong Kong\\
    \{tangshuai1, zhuleyao\_scu\}@stu.scu.edu.cn, gokeyhps@scu.edu.cn, \\haoliang.li@cityu.edu.hk, \{hao.ren, yinjie\}@scu.edu.cn
}

\begin{document}

\maketitle

\begin{abstract}
With the rapid advancement of generative artificial intelligence (AI) technologies, attributing AI-generated images to their source models has become increasingly essential for forensic analysis. However, existing open-set attribution methods still struggle to generalize effectively to samples generated by unseen generative models with diverse architectures and generation mechanisms. In this work, we propose a novel open-set model attribution framework based on Hierarchical Text-mapped Visual Outlier Exposure (HTVOE), where the key idea is to construct diverse outliers via cross-modal mapping, guided by hierarchical dependencies between generative model families and their architecture. Specifically, we first design a Unified Text-image Hierarchical Structure (UTHS) for attribution feature extraction, which explores multi-scaled generation artifacts with their textual prompt tuning from the architecture level to the model level. Then, to allow a more discriminative decision boundary to identify unknown models, we develop a Text-mapped Visual Outlier Generation (TVOG) module to generate visual outliers by introducing ``unknown’’ text prompts as textual outliers and mapping outliers to the visual feature space with the mixup operation. Finally, a Cross-level and Cross-modality Alignment module is proposed to facilitate alignment of attribution clues across different levels and modalities. Experiments are conducted on plenty of generative models of five architectures, and the results verify the superiority of HTVOE compared to state-of-the-art attribution methods and the efficiency of our outlier generation strategy to boost the open-set recognition ability.
\end{abstract}


\section{Introduction}
\label{sec:introduction}

Nowadays, the rapid advancement of artificial intelligence (AI) content generation technologies \cite{wang2025training,Wang2026chain} has brought considerable benefits to various fields, such as entertainment and art design. 
However, the widespread use of generated images poses substantial risks, particularly in relation to the creation of misinformation \cite{zhang2025security}. Consequently, there have been many efforts in the forensic techniques of AI-generated images \cite{mu2026no}. More specifically, the issue of model attribution for AI-generated images has garnered significant attention, which targets on identifying the source model of generated images. Model attribution analysis can provide fine-grained forensic information to protect intellectual property and trace responsibility in legal proceedings \cite{wang2026attribution}.

\begin{figure}[t]
      \centering
      \includegraphics[width=0.46\textwidth]{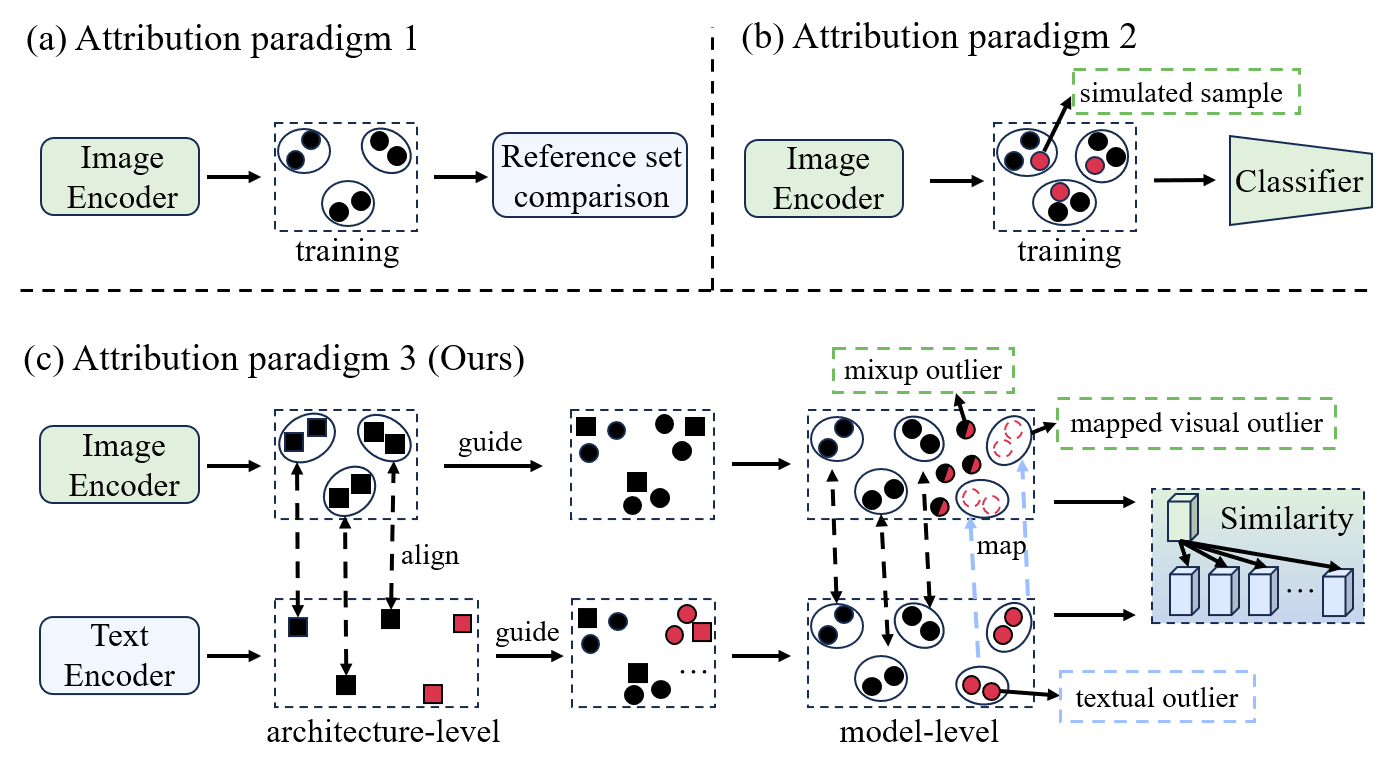}
      \caption{Paradigms of our proposed method and existing attribution methods. (a) illustrates reference-based methods. (b) illustrates classification-based methods cooperated with sample simulation. (c) highlights the key components in our approach, which involves the concept of text-image hierarchy and the generation of outliers.}
      \label{fig:paradigm}
\end{figure}

To address this issue, early approaches \cite{frank2020leveraging} focused on constructing traditional convolution networks to identify unique fingerprints \cite{marra2019gans} caused by Generative Adversarial Network (GAN). However, they are restricted to closed-set attribution and struggle to handle unknown generative models. Therefore, recent research has started to work on the open-set attribution problem, which can be classified into two categories according to attribution pipelines: reference-based methods \cite{li2024handcrafted,wang2026attribution} and classification-based methods \cite{cioni2024clip,fei2026one}. As shown in Fig. \ref{fig:paradigm} (a), reference-based methods aim to train a feature extractor on a closed-set training set, but their performance is limited by the quality of the reference set. Fig. \ref{fig:paradigm} (b) illustrates the classification-based methods, which mainly train multi-class classifiers or expand the feature space with simulated samples. Due to insufficient artifact exploration and reliance on closed-set features, they remain ineffective for open-set attribution.

\begin{figure}[t]
      \centering
      \includegraphics[width=0.47\textwidth]{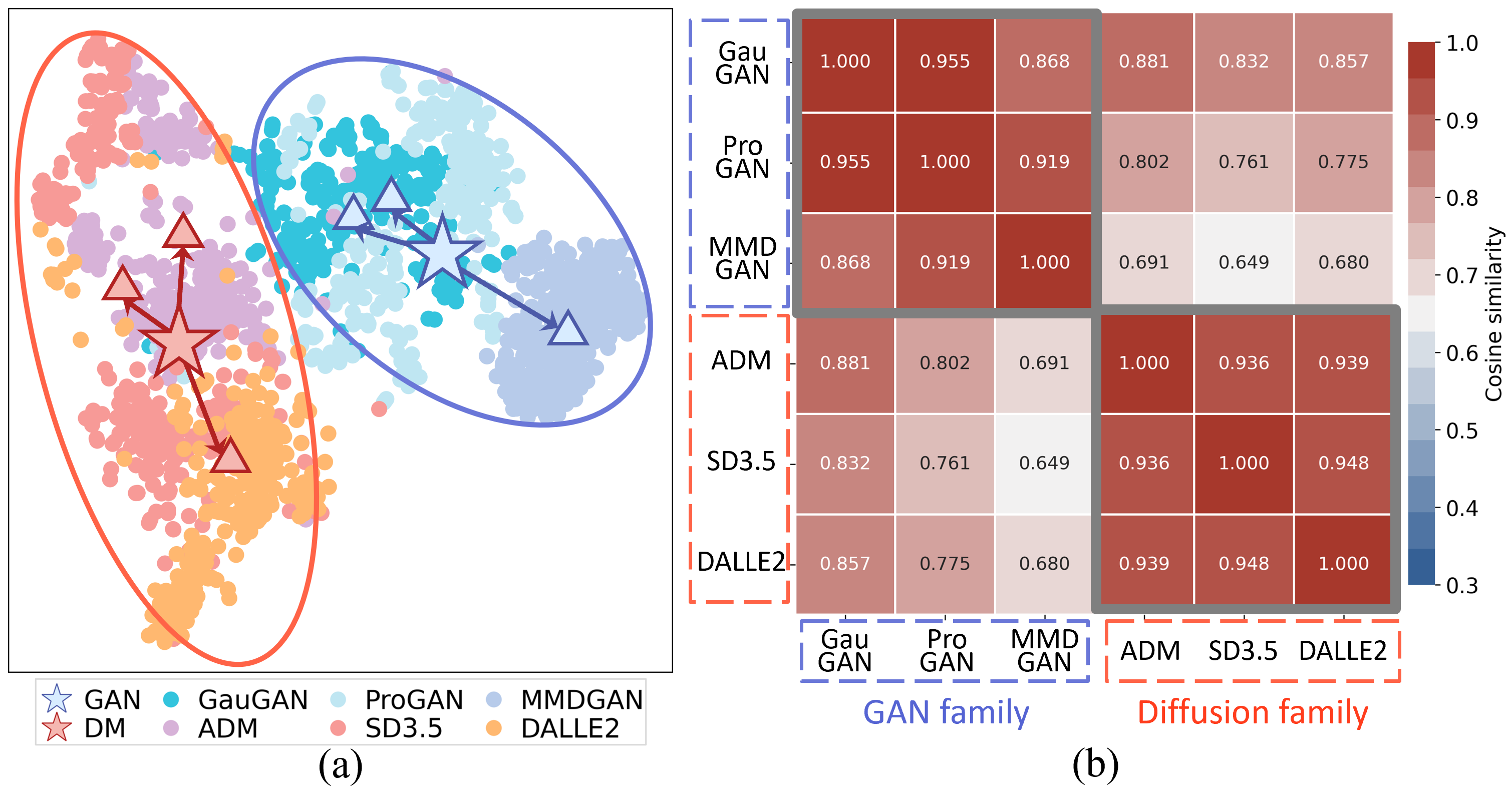}
      \caption{(a) The distributions of attribution features obtained from different generated images in the visual feature space via t-SNE. (b) The cosine similarity matrix of attribution features across generative models. Visual features exhibit \textit{hierarchical separability}: architectures form distinct manifolds, within which individual models cluster more tightly.}

      \label{fig:xception_tsne}
\end{figure}

To illustrate the intrinsic characteristics of generation artifacts, we begin with a toy experiment, where the pretrained Contrastive Language-Image Pre-training (CLIP) visual model is utilized as a basic attribution feature extractor \cite{li2024handcrafted}. The feature distributions of different models and their feature similarity matrix are visualized in Fig. \ref{fig:xception_tsne}. It can be observed that features belonging to the same architecture form a relatively compact cluster with higher intra-architecture similarity. This phenomenon suggests that models with the same/similar architecture tend to share similar generation artifacts, where architecture refers to the core structure/pipeline shared by multiple models. Moreover, textual information, such as architecture- and model-level labels, can provide valuable supervision for multi-modal learning \cite{xie2025fgclip}, and is easy to organize hierarchical semantics as complementary priors. Unfortunately, previous attribution methods only leverage model-level visual information without architecture-level and textual information, leading to a key question: \textit{\textbf{Can more comprehensive attribution clues be learned by jointly exploiting architecture- and model-level information from both visual and textual modalities?}}

On the other hand, to overcome the limitation of relying solely on closed-set features, we draw inspiration from out-of-distribution (OOD) detection, where outlier exposure improves open-set recognition by introducing outliers outside the closed-set distribution. Existing methods generate outliers in either the visual \cite{gao2025good} or textual \cite{le2025dualcnst} space. However, directly applying these methods for open-set model attribution encounters the problems of estimating artifact distribution \cite{gao2025good} and reliance on the natural language comprehension of pretrained models \cite{le2025dualcnst}. An intuitive question arises: \textit{\textbf{How to efficiently generate outliers for open-set model attribution?}}

To address above questions, as shown in Fig. \ref{fig:paradigm} (c), we propose an open-set model attribution framework based on Hierarchical Text-mapped Visual Outlier Exposure (HTVOE). Specifically, inspired by hierarchical visual and textual dependency priors of generative models, a Unified Text-image Hierarchical Structure (UTHS) is designed based on CLIP considering both visual and textual modalities. In UTHS, a conditional network is constructed to extract architecture-model dependency for the textual modality, while a Multi-scale Dilated Convolution Adapter (MDC-Adapter) is designed to capture globally consistent generation artifacts for the visual modality. Then, a Text-Mapped Visual Outlier Generation (TVOG) module is developed, introducing \textbf{``unknown prompts''} as textual outliers and mapping them into the visual feature space. Furthermore, mixup is applied to enhance outlier diversity. Finally, a Cross-level and Cross-modality Alignment module is designed to support mining relationships between architecture- and model-level fingerprints and refine the mapping of textual outliers to the visual feature space. The main contributions of this paper are:
\begin{itemize}
    \item We propose an open-set model attribution framework based on Hierarchical Text-mapped Visual Outlier Exposure, which enhances attribution capability and open-world generalization by involving the concept of text-image hierarchy and the generation of outliers.
    \item We construct a Unified Text-image Hierarchical Structure for attribution feature extraction, where the hierarchical prompt tuning is designed for the textual modality and a multi-scale dilated convolution adapter is equipped in the image encoder to learn visual artifacts more efficiently.
    \item We develop a Text-mapped Visual Outlier Generation module that produces textual outliers through ``unknown’’ prompts at different attribution levels and maps them to the visual feature space with mixup techniques to obtain diverse outliers.
    \item We design a Cross-level and Cross-modality Alignment module to optimize attribution network by considering cross-level dependencies and cross-modality alignment.
\end{itemize}

\section{Related Work}

\subsection{Closed-set Model Attribution}
Closed-set model attribution refers to the scenario where the test and training images are generated by the same set of models. As discovered in \cite{yu2019attributing,marra2019gans},  unique fingerprints of generated images can be used for model attribution. DCT-CNN \cite{frank2020leveraging} investigates the characteristics of generated images in the frequency domain. DNA-Det \cite{yang2022deepfake} treats image transformation classification as a pre-training task to learn similar GAN fingerprints. More advanced methods \cite{zhu2025maid} leverage the pretrained diffusion model as a denoising autoencoder to extract features as input of the attribution network. These methods focused on solving the multi-class classification problem in closed-set scenarios, but they were unable to handle images generated by unseen models. 

\subsection{Open-set Model Attribution}
Researchers started to address model attribution in open-set scenarios with test images generated by models unseen during training. These methods can be divided into reference-based and classification-based methods.

\textbf{Reference-based Methods.} Reference-based methods attribute images by comparing them with a pre-collected reference set based on feature similarity. Guarnera \textit{et al.} \cite{guarnera2022exploitation} proposed learning attribution features based on metric learning and performed K-Nearest Neighbor classification. Abady \textit{et al.} \cite{abady2024siamese} introduced a Siamese network to perform reference-based verification. Then, Li \textit{et al.} \cite{li2024handcrafted} designed a low-shot attribution feature extractor based on handcrafted filters and a pretrained CLIP model, using a dual-margin contrastive loss to distinguish images from unknown sources. LIDA \cite{wang2026attribution} introduced a retrieval-based paradigm using low-bit fingerprints to achieve open-set generator attribution.

\begin{figure*}[t]
      \centering
      \includegraphics[width=0.9\textwidth]{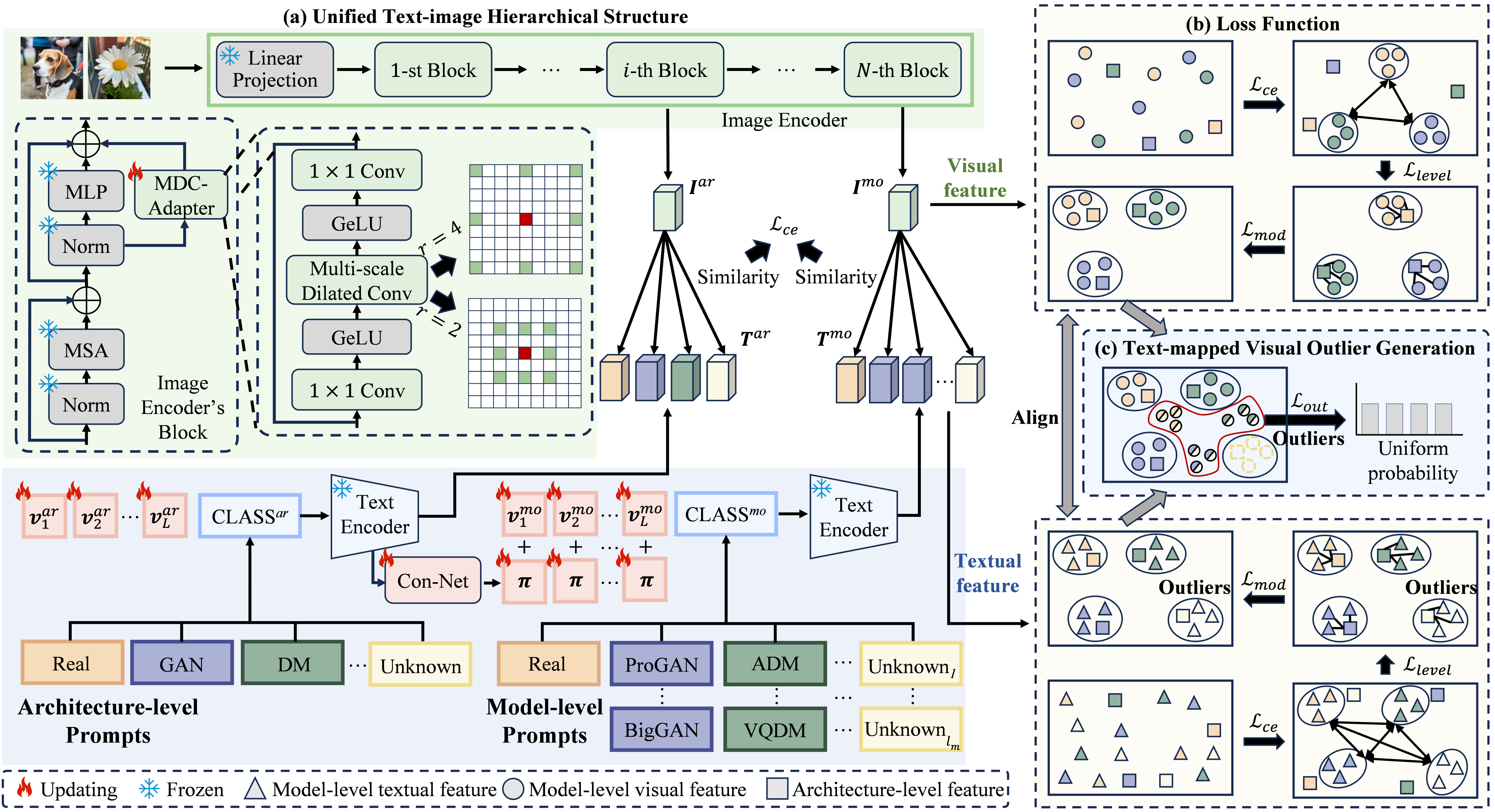}
      \caption{The overview of our HTVOE framework. (a) Hierarchical attribution features are obtained using the text encoder with a Con-Net and the image encoder equipped with the MDC-Adapter. For simplicity, only abbreviations of architecture and model names are presented. (b) Cross-level alignment ($\mathcal{L}_{level}$), cross-modal alignment ($\mathcal{L}_{mod}$) and cross entropy ($\mathcal{L}_{ce}$) are used to optimize the attribution network. (c) The textual outliers generated by the ``unknown'' prompts are mapped to the visual feature space and mixup is adopted to enhance the diversity.}
      \label{fig:framework}
\end{figure*}

\textbf{Classification-based Methods.} Classification-based methods train a classifier on learned features and categorize images into predefined sources. Yang \textit{et al.} \cite{yang2021learning} proposed a disentangling method of GAN fingerprints for attribution classification. To enrich sample diversity, POSE \cite{yang2023progressive} constrains features to simulate data around known samples, thus expanding closed-set samples in the feature space. Furthermore, Cioni \textit{et al.} \cite{cioni2024clip} utilized the pre-trained image encoder for rejection in open-set recognition. More recently, Fei \textit{et al.} \cite{fei2026one} proposed a dynamic fingerprint simulator to simulate unknown generative models. Although these methods can achieve basic open-set attribution ability, they still suffer from insufficient exploration of intrinsic characteristics of generation artifacts and limited generalization to unseen architectures.

\section{Method}
In this paper, to enable the promising open-set attribution ability, we propose an open-set model attribution framework based on Hierarchical Text-mapped Visual Outlier Exposure (HTVOE), as shown in Fig. \ref{fig:framework}.

\subsection{Revisiting CLIP}
\label{sec:clip}
CLIP, a vision-language pre-trained model for aligning images and texts, has been applied for AI-generated image detection \cite{zhang2025towards} and attribution \cite{cioni2024clip}. It consists of an image encoder $\mathcal{F}$ and a text encoder $\mathcal{G}$, which map an image $\mathbf{x}$ and a text prompt $\mathbf{t}$ into a shared feature space, yielding image and text features $\mathbf{I}=\mathcal{F}(\mathbf{x})$ and $\mathbf{T}=\mathcal{G}(\mathbf{t})$, respectively. Prediction probabilities are computed from the cosine similarities between $\mathbf{I}$ and $\mathbf{T}$:
\begin{equation}
    \label{eq:clip_prob} P(y=c|\mathbf{x})=\frac{exp\left(\mathbf{I}^{\top}\mathbf{T}_{c}/\tau\right)}{\sum_{j=1}^{C}exp\left(\mathbf{I}^{\top}\mathbf{T}_{j}/\tau\right)}
\end{equation}
where $C$ is the number of classes, $\mathbf{T}_c$ denotes a text feature of class $c$ and $\tau$ is a temperature parameter. The model is optimized using the cross-entropy loss $\mathcal{L}{ce}$.

Prompt design is crucial to CLIP's downstream performance. Instead of manually crafted templates (e.g., ``a photo of [CLASS]''), CoOp \cite{zhou2022learning} proposes prompt tuning by introducing a learnable matrix $\mathbf{V}$ composed of $L$ context vectors to automatically adapt prompts:
\begin{equation}
    \label{eq:coop}
    \mathbf{p} = \{\mathbf{v}_1, \mathbf{v}_2, \ldots, \mathbf{v}_L, \mathbf{e}\}
\end{equation}
where $\mathbf{e}$ is the word embedding of ``[CLASS]'' and $\mathbf{v}$ is a vector with the same dimension as the word embedding.

\subsection{Unified Text-image Hierarchical Structure}
\label{sec:hierarchial}
According to the analysis in Sec. I, visual artifacts of generative models exhibit hierarchical dependencies. Specifically, images produced by models using the same/similar generative architecture tend to form architecture-level clusters in the visual feature space, while they can also be attributed according to model-specific patterns. To leverage these hierarchical relationships, we design a Unified Text-image Hierarchical Structure (UTHS) that utilizes both architecture- and model-level information as attribution prior knowledge during training. Compared with applying a single label in previous methods \cite{cioni2024clip}, richer clues of both architecture- and model-level dependencies can be explored by jointly considering visual and textual hierarchies. 

\textbf{Hierarchical prompt tuning for textual modality.} As shown in Fig. \ref{fig:framework} (a), each generated image is assigned two hierarchical labels: an architecture-level label $z_n$ and a model-level label $y_m^{z_n}$, where multiple models share the same architecture. The architecture- and model-level label sets are denoted as $\mathcal{Z} = \{ z_1, \ldots, z_N\}$ and $\mathcal{Y}_n=\{y_1^{z_n}, \ldots, y_{M_n}^{z_n}\}$, respectively. To create supervision cues, these labels are encoded into text prompts and aligned with visual features in a shared feature space. It should be noted that the architecture-level and model-level prompts are learnable and the construction of textual labels (i.e. ``[CLASS]’’) is flexible rather than using semantically dependent text.

To embed hierarchy into prompt learning, we first encode architecture-level prompts ($\mathbf{p}^{ar}$) as textual priors, guiding learnable model-level prompts ($\mathbf{p}^{mo}$). Specifically, to bridge the gap between hierarchical levels, we design a Conditional Network (Con-Net) with a two-layer bottleneck structure. Con-Net aims to adjust model-level prompts according to architecture-level text features, allowing them to be initialized and optimized with architecture-level priors. Taking $\mathbf{p}_n^{ar}$ as an example:
\begin{equation}
    \label{eq:architecture_prompt}
    \mathbf{p}_n^{ar} = \{\mathbf{V}_{n}^{ar}, \mathbf{e}_n\}
\end{equation}
where $\mathbf{p}_n^{ar}$ and $\mathbf{V}_n^{ar}$ are the text prompt and the learnable matrix for the $n$th architecture, respectively. $\mathbf{e}_n$ is the word embedding of $z_n$ using CLIP. Then, the model-level prompts are expressed as:
\begin{equation}
    \label{eq:model_prompt}
    \mathbf{p}_m^{mo} = \{Con\text{-}Net\left(\mathbf{T}_n^{ar}\right) + \mathbf{V}_{m}^{mo}, \mathbf{e}_m^{z_n}\}
\end{equation}
where $\mathbf{T}_n^{ar}$ is the architecture-level text feature, namely $\mathbf{T}_n^{ar}=\mathcal{G}\left(\mathbf{p}_n^{ar}\right)$. $\mathbf{e}_m^{z_n}$ is the word embedding of $y_m^{z_n}$ belonging to the $m$th generative model with the $n$th architecture.

\textbf{Multi-scale dilated convolution adapter for visual modality.} For the image encoder, we utilize the intermediate and final outputs as the architecture-level and model-level attribution features, respectively. Following the idea of \cite{huang2024coarse}: intermediate layers are expected to capture general architecture-level artifacts, while the final layer encodes model-specific patterns.

However, the vanilla vision encoder pretrained on natural images was optimized for semantic understanding, which may overlook subtle global generation artifacts critical for attribution. To address this, we propose a Multi-scale Dilated Convolution Adapter (MDC-Adapter), which is equipped in the blocks of the image encoder to suppress semantic interference and enhance global generation trace extraction, as shown in Fig. \ref{fig:framework} (a). Specifically, given an intermediate output feature $\mathbf{f}_{i-1}$ in the $(i-1)$th block of the image encoder, the output of the $i$th block is expressed as follows:
\begin{align}
    \label{eq:output_adapter}
     \mathbf{f}_{temp} &= \mathbf{f}_{i-1} + MSA(LN(\mathbf{f}_{i-1})) \\
    \mathbf{f}_{i} = \mathbf{f}_{temp} + &MLP(LN(\mathbf{f}_{temp}))+s\cdot A(LN(\mathbf{f}_{temp})) 
\end{align}
where $MSA(\cdot)$, $MLP(\cdot)$ and $LN(\cdot)$ denote the Multi-head Self-Attention layer, the Multilayer Perceptron, and the Layer Norm, respectively. ${A(\cdot)}$ represents the MDC-Adapter and $s$ is the scale factor to control the importance of features. The MDC-Adapter comprises three convolution layers, including a Multi-scale Dilated Convolution, to better aggregate slight but globally consistent generation artifacts \cite{tang2025towards} that are often ignored by classical convolutions. The dilated convolution is formulated as:
\begin{equation}
    \label{eq:dilated_conv}
    \mathbf{f}^{r}_{out}(i,j) = \sum_{u}\sum_{v}\boldsymbol{\omega}(u,v)\mathbf{f}_{in}(i+r\cdot{u},j+r\cdot{v})
\end{equation}
where $(i,j)$ represents the coordinates of elements and $\mathbf{f}_{in}$ is the input. $\boldsymbol{\omega}$ denotes the convolution kernel, and $r$ is the dilation rate. Here, Dilated Convolutions with different dilation rates capture multi-scale forensic information, whose outputs are aggregated by element-wise addition: $\label{eq:multi_dilated} \mathbf{f}_{add}(i,j) = \sum_{r \in \mathcal{R}} \mathbf{f}^{r}_{out}(i,j)$, where $\mathcal{R}$ is the set of dilation rates.

\subsection{Text-mapped Visual Outlier Generation}
\label{sec:outlier}
A key challenge in open-set generative model attribution is the lack of prior information of unknown models during training, making clear decision boundaries difficult to establish. Outlier Exposure (OE) in the OOD problem offers a promising solution by introducing or generating outliers to simulate unknown categories, thereby helping the attributor to better discriminate between known and unknown samples. Unfortunately, directly applying traditional OE methods \cite{gao2025good} is less effective for model attribution due to the lack of forensics-specific cues in visual and textual modalities. 

To address these issues, we propose a Text-mapped Visual Outlier Generation (TVOG) method that constructs outliers in the textual space and maps them into the shared CLIP feature space to serve as visual-space outliers. Specifically, two requirements are considered: well-separated textual outliers and cross-modality aligned textual embeddings. As shown in Fig. \ref{fig:framework} (a), our TVOG module introduces learnable textual prompts $l_a$ as \textbf{``unknown prompt’’} to represent novel unknown architectures. Thus, the architecture-level label set is updated as $\mathcal{Z}’= \mathcal{Z} \cup \mathcal{Z}_u$ and $\mathcal{Z}_u =\{z_{N+1}, \ldots, z_{N+l_a}\}$. Consequently, for an unknown architecture-level label, its model-level label set is defined as $\mathcal{Y}_{n'}=\{y_1^{z_{n'}}, \ldots, y_{l_m}^{z_{n'}}\}$ subject to $n' \geq N+1$. Please note that the string (i.e., ``[CLASS]’’) in unknown prompts can be arbitrary, as the learnable vectors are encoded and optimized to align with visual features for effective matching. In addition, benefiting from the cross-modality alignment, as shown in Fig. \ref{fig:framework} (c), textual outliers can be naturally mapped to the visual space as outliers, which are key to open-set attribution.

To further enhance the diversity and density of outliers, we mix up the known visual features with the generated outliers via a linear summation operation. Intuitively, the mixed outliers tend to cover the region between the textual outliers and known visual features, which improves controllability and expands unknown areas in the feature space. The construction of the outlier set can be expressed as follows:
\begin{equation}
    \label{eq:mixup}
    \mathcal{O} = \{\alpha\mathbf{I}_{i}^{mo} + (1-\alpha) \mathbf{T}_j^{mo}|i\in \{1,\ldots, B\}, j\in\mathcal{Y}_{n'}\}
\end{equation}
where $\alpha \sim Beta(\beta, \beta)$ and $\beta \in (0,\infty)$. $Beta(\cdot, \cdot)$ denotes the Beta distribution and $B$ is the batch size. For outliers, the attribution network should not be able to classify them into known classes. In other words, the prediction scores of outliers should roughly follow a uniform distribution (i.e., random guess). Thus, the outlier loss is defined as follows:
\begin{equation}
    \label{eq:outlier}
    \mathcal{L}_{out} = \sum_{\mathbf{x}_o\in\mathcal{O}}KL(\mathcal{U}(y), P(y|\mathbf{x}_o))
\end{equation}
where $KL(\cdot, \cdot)$ denotes the Kullback-Leibler divergence between two distributions. $\mathcal{U}(y)$ is the uniform distribution and $P(y|\mathbf{x}_o)$ is the prediction probability of an outlier $\mathbf{x}_o$.

\subsection{Cross-level and Cross-modality Alignment Loss Function}
To achieve effective open-set model attribution, we focus on two key optimization goals: (1) cross-level alignment, enforcing the hierarchical dependency between the architecture-level features and corresponding model-level features, and (2) cross-modal alignment, preserving visual-textual alignment for reliable outlier mapping. Therefore, we propose loss functions comprising two components as follows, and Fig. \ref{fig:framework} (b) also presents their roles and interactions.

\textbf{Cross-level alignment.} To exploit the hierarchical relationship between generative architectures and their corresponding models, we enforce alignment between model- and architecture-level features in both modalities via cosine similarity loss:
\begin{align}
    \mathcal{L}_{sim}^{T} &= \sum_{n=1}^{N+l_a}\sum_{j\in\mathcal{Y}_n}(1 - cos<\mathbf{T}_n^{ar}, \mathbf{T}_j^{mo}>) \\
    \mathcal{L}_{sim}^{I} &= \sum_{i=1}^{B}\sum_{j\in\mathcal{D}_i}(1 - cos<\mathbf{I}_i^{ar}, \mathbf{I}_j^{mo}>)
\end{align}
where $cos<\cdot,\cdot>$ denotes the cosine similarity. $\mathbf{T}_j^{mo}$ and $\mathbf{I}_j^{mo}$ are the model-level features whose corresponding architecture-level features are $\mathbf{T}_{i}^{ar}$ and $\mathbf{I}_i^{ar}$, respectively. $\mathcal{D}_i$ denotes the index set of samples in a batch that belong to the $i$th sample's architecture. Finally, the cross-level alignment loss is defined as follows:
\begin{equation}
    \label{eq:inter}
    \mathcal{L}_{level} = \mathcal{L}_{sim}^{T} + \mathcal{L}_{sim}^{I}
\end{equation}

\textbf{Cross-modality alignment between visual and textual features.} Although the pre-trained CLIP has a strong text-image alignment property, this property may drift during adaptation to downstream tasks \cite{ruan2024enhancing}. Therefore, to allow textual outliers to be effectively mapped into the shared visual space, we explicitly enforce the alignment between textual and visual features via the following loss:
\begin{equation}
    \label{eq:modality}
    \mathcal{L}_{mod} = \sum_{i=1}^{B}d(\mathbf{I}_i^{ar},\mathbf{T}_c^{ar}) + \sum_{i=1}^{B}d(\mathbf{I}_i^{mo},\mathbf{T}_c^{mo})
\end{equation}
where $d(\cdot, \cdot)$ denotes the calculation of the Euclidean Distance and $\mathbf{T}_{c}$ is the textual feature of the $i$th sample's category $c$, which has the same dimension as the visual features $\mathbf{I}_i$.

Additionally, the architecture- and model-level label information is also used to calculate the cross-entropy losses ($\mathcal{L}_{ce}^{ar}$ and $\mathcal{L}_{ce}^{mo}$). Thus, the overall loss can be expressed as follows:
\begin{equation}
    \label{eq:overall_loss}
    \mathcal{L} = \lambda_1\mathcal{L}_{ce} + \lambda_2\mathcal{L}_{level} + \lambda_3\mathcal{L}_{mod} + \lambda_4\mathcal{L}_{out},
\end{equation}
where $\mathcal{L}_{ce}=\mathcal{L}_{ce}^{ar}+\mathcal{L}_{ce}^{mo}$. $\lambda_i$ is the weight parameter.

\begin{table*}[t]
    \centering 
    \setlength{\tabcolsep}{1mm}
    \begin{tabular}{cccccccccc}
        \bottomrule
        \multirow{2}{*}{Type} & \multirow{2}{*}{Method} & \multirow{2}{*}{Published} & Closed-Set & \multicolumn{2}{c}{Unseen GAN} & \multicolumn{2}{c}{Unseen Diffusion} & \multicolumn{2}{c}{Unseen All} \\ \cmidrule(r){4-4} \cmidrule(r){5-6} \cmidrule(r){7-8} \cmidrule(r){9-10}
        & & & ACC & AUC & OSCR & AUC & OSCR & AUC & OSCR \\ \hline
        \multirow{4}{*}{\begin{tabular}[c]{@{}c@{}}Closed-Set\\ Method\end{tabular}} & Yu \textit{et al.} \cite{yu2019attributing} & ICCV'19 & 79.82 & 73.44 & 64.47 & 69.19 & 61.20 & 70.98 & 62.57 \\
        & DCT-CNN \cite{frank2020leveraging} & ICML'20 & 87.30 & 76.12 & 70.91 & 73.94 & 68.77 & 74.86 & 69.64 \\
        & DNA-Det \cite{yang2022deepfake} & AAAI'22 & 91.82 & 88.01 & 83.40 & 80.48 & 76.80 & \underline{83.76} & 79.67 \\
        & MAID \cite{zhu2025maid} & ICASSP'25 & 98.07 & 74.61 & 74.33 & 84.00 & \underline{83.42} & 80.04 & 79.59 \\ \hline
        \multirow{5}{*}{\begin{tabular}[c]{@{}c@{}}Open-Set\\ Method\end{tabular}} & Girish \textit{et al.} \cite{girish2021towards} & ICCV'21 & 88.79 & 75.93 & 73.01 & 81.69 & 77.50 & 79.27 & 75.53 \\
        & POSE \cite{yang2023progressive} & CVPR'23 & 88.48 & 82.78 & 76.90 & 73.80 & 69.55 & 77.58 & 72.65 \\
        & Li \textit{et al.} \cite{li2024handcrafted} & ACMMM'24 & \underline{99.20} & 84.78 & 80.23 & \underline{85.28} & 83.40 & 82.06 & 80.86 \\
        & Cioni \textit{et al.} \cite{cioni2024clip} & ECCVW'24 & 98.22 & \underline{90.04} & \underline{89.40} & 78.89 & 78.45 & 83.59 & \underline{83.06} \\
        & One for All \cite{fei2026one} & AAAI'26 & 94.01 & 80.02 & 77.16 & 75.81 & 74.05 & 77.58 & 75.36 \\
        & HTVOE (Ours) & - & \textbf{99.41} & \textbf{97.14} & \textbf{96.87} & \textbf{93.39} & \textbf{93.14} & \textbf{94.98} & \textbf{94.73} \\
        \toprule
    \end{tabular}
    \caption{Performance evaluation and comparison with other state-of-the-art methods in Protocol-1 ($\%$).\label{tab:open-set-1}}
\end{table*}

\begin{table*}[t]
    \centering
    \setlength{\tabcolsep}{1mm}
    \begin{tabular}{cccccccccccc}
        \bottomrule
        \multirow{2}{*}{Type} & \multirow{2}{*}{Method} & \multirow{2}{*}{Published} & Closed-Set & \multicolumn{2}{c}{Unseen Flow} & \multicolumn{2}{c}{Unseen VAE} & \multicolumn{2}{c}{Unseen AR} & \multicolumn{2}{c}{Unseen All} \\ \cmidrule(r){4-4} \cmidrule(r){5-6} \cmidrule(r){7-8} \cmidrule(r){9-10} \cmidrule(r){11-12}
        & & & ACC & AUC & OSCR & AUC & OSCR & AUC & OSCR & AUC & OSCR \\ \hline
        \multirow{4}{*}{\begin{tabular}[c]{@{}c@{}}Closed-Set\\ Method\end{tabular}} & Yu \textit{et al.} & ICCV'19 & 79.82 & 55.11 & 50.86 & 81.52 & 70.05 & 78.43 & 67.93 & 73.37 & 64.19 \\
        & DCT-CNN & ICML'20 & 87.30 & 8.67 & 7.31 & 68.34 & 65.83 & 76.70 & 71.01 & 57.26 & 55.48 \\
        & DNA-Det & AAAI'22 & 91.82 & 13.98 & 13.81 & 62.24 & 60.71 & 86.72 & 82.10 & 62.37 & 59.72 \\
        & MAID & ICASSP'25 & 98.07 & 95.75 & 94.57 & 93.61 & 92.74 & 91.31 & 90.56 & 93.00 & 92.11 \\ \hline
        \multirow{5}{*}{\begin{tabular}[c]{@{}c@{}}Open-Set\\ Method\end{tabular}} & Girish \textit{et al.} & ICCV'21 & 88.79 & 76.56 & 73.58 & 85.46 & 80.86 & 82.56 & 78.17 & 81.78 & 77.72 \\
        & POSE & CVPR'23 & 88.48 & 74.23 & 70.40 & 73.13 & 69.69 & 87.45 &  80.60 & 80.56 & 75.32 \\
        & Li \textit{et al.} & ACMMM'24 & \underline{99.20} & \underline{96.87} & 94.83 & 87.84 & 65.72 & \underline{93.09} & \underline{91.44} & 88.91 & 86.37 \\
        & Cioni \textit{et al.} & ECCVW'24 & 98.22 & 96.62 & \underline{95.71} & \underline{98.17} & \underline{97.04} & 91.11 & 90.49 & \underline{94.25} & \underline{93.43} \\
        & One for All & AAAI'26                    & 94.01           & 40.12           & 39.90           & 87.67           & 84.96           & 81.32           & 79.10           & 72.61           & 70.76           \\
        & HTVOE (Ours) & - & \textbf{99.41} & \textbf{99.22} & \textbf{98.81} & \textbf{99.54} & \textbf{99.06} & \textbf{99.05} & \textbf{98.61} & \textbf{99.21} & \textbf{98.77} \\
        \toprule
    \end{tabular}
    \caption{Performance evaluation and comparison with other state-of-the-art methods in Protocol-2 ($\%$).\label{tab:open-set-2}}
\end{table*}

\section{Experiments}
\subsection{Setup}

\textbf{Datasets.} To comprehensively evaluate the proposed framework in both closed-set and open-set settings, we construct a dataset consisting of real images and fake images generated by a variety of generative models from different architectures, including GAN-based, diffusion-based, flow-based, VAE-based, and auto-regressive-based architectures. In practice, real images are sampled from ImageNet \cite{deng2009imagenet}, while synthetic images are collected from 22 publicly available generators, covering a wide range of generation paradigms. For each generator, if it is used in the training phase, only 250 images are produced to construct a low-shot setting of model training \cite{li2024handcrafted}. For testing, each generator produces 2000 images. Considering prior works \cite{li2024handcrafted}, two experimental protocols are established to assess different open-set scenarios. 

\textbf{Protocol-1} evaluates the ability to identify unseen generators whose architectures have been seen during training. Specifically, the training set comprises real images and generated images from 8 Seen Models, including 4 GAN-based (ProGAN \cite{karras2018progressive}, StarGAN \cite{choi2018stargan}, CycleGAN \cite{zhu2017unpaired}, BigGAN \cite{brock2018large}) and 4 diffusion-based (Glide \cite{nichol2021glide}, ADM \cite{dhariwal2021diffusion}, diffusion1.5 \cite{rombach2022high}, VQDM \cite{gu2022vector}). During testing, for closed-set evaluation, samples are also collected from ImageNet and these Seen Models. In addition, 10 Unseen Models of the seen architectures are introduced to provide the open-set samples, including GAN-based (StyleGAN \cite{karras2019style}, GauGAN \cite{park2019semantic}, SAGAN \cite{zhang2019self}, MMDGAN \cite{binkowski2018demystifying}) and diffusion-based (DALLE2 \cite{ramesh2022hierarchical}, Midjourney \cite{MidJourney}, diffusion1.4 \cite{rombach2022high}, Wukong \cite{wukong}, flux \cite{flux}, diffusion3.5 \cite{diffusion3.5}).

\textbf{Protocol-2} assesses the generalization towards unseen architectures. The training set is identical to Protocol-1, while the testing set includes images generated by unseen architectures, including flow-based (Glow \cite{kingma2018glow}), VAE-based (NVAE \cite{vahdat2020nvae}), and autoregressive (AR) models (Infinity \cite{han2025infinity} and CCA \cite{chentoward}), whose generative mechanisms are fundamentally different from GANs and diffusion models.

\textbf{Evaluation metric.} Following \cite{yang2023progressive}, accuracy (ACC) is adopted to evaluate performance in the closed-set scenario, and Area Under ROC Curve (AUC) and Open Set Classification Rate (OSCR) are employed for open-set attribution. For fair comparison, all SOTA methods are trained on our dataset using their officially released code. In experiments, all results are reported as the average over five runs.

\textbf{Settings.} In the proposed framework, the pre-trained CLIP with ViT-L/14 \cite{radford2021learning} is applied as the image encoder, where its parameters are frozen during training, except for MDC-Adapters. Outputs from its 21st and 24th blocks are taken as architecture-level and model-level features. For the text encoder, the length $L$ of the learnable prompt (i.e. $\mathbf{v}_L$ in Eq. \ref{eq:coop}) is set to 4. For constructing unknown prompts, the number of unknown architectures ($l_a$) and the number of unknown models ($l_m$) are set to 4 and 8, respectively. During training, images are randomly cropped to 224$\times$224. The batch size is 16 and the training epochs are 30. The Adam optimizer is applied with a learning rate of $10^{-4}$. For the image encoder, the MDC-Adapter is assigned a weight $s$ of 0.1 and the two dilation rates $r$ are set to 2 and 4. In the Beta distribution, $\beta$ is set to 10. For weights of different loss functions, $\lambda_1 = \lambda_2 = \lambda_4 = 1$ and $\lambda_3 = 0.1$.


\subsection{Performance Evaluation}
\label{sec:comparison}
\textbf{Performance in Protocol-1.} We first evaluate the closed-set and open-set performance of our proposed framework against SOTA methods in Protocol-1. As shown in Table \ref{tab:open-set-1}, our HTVOE outperforms other methods in all cases. For the closed-set scenario, it is easy for advanced methods to achieve satisfactory performance (i.e., ACCs are higher than 98\%). On the other hand, for the open-set scenario, HTVOE achieves an outstanding performance, where its AUC and OSCR of all unseen models are 94.98\% and 94.73\%, respectively. These results are higher than those of SOTA methods by more than 10\%, demonstrating that our UTHS and TVOG benefit the identification of unseen models. Interestingly, unseen diffusion models are more difficult to attribute than unseen GAN models for most methods. We attribute this phenomenon to the cascaded up-sampling blocks and single-step generation processes of early GANs that are more likely to produce distinct periodic fingerprints. 

\textbf{Performance in Protocol-2.} In practical applications, it is necessary for attribution methods to handle models with unknown architectures. Thus, our method is further evaluated under Protocol-2 to investigate effectiveness on unseen architectures. As shown in Table \ref{tab:open-set-2}, HTVOE is still superior compared to existing methods, achieving results over 99\% in most cases. Counterintuitively, MAID, despite being a closed-set method, achieves remarkable performance, possibly because its inverse diffusion extracts distinguishable noises from unseen architectures. Furthermore, methods leveraging pretrained models (Li \textit{et al.} and Cioni \textit{et al.}) achieve better performance in identifying generators with unseen architectures than earlier methods relying on conventional convolutional networks. This result infers that large pretrained models can serve as a useful attribution feature extractor backbone. Besides, by considering our hierarchical structure and outlier exposure, open-set attribution ability can be further improved.  

\begin{table}[t]
    \centering 
    \setlength{\tabcolsep}{1mm}
    \begin{tabular}{@{}c|ccc|ccc@{}}
\toprule
\multirow{3}{*}{Method} & \multicolumn{3}{c|}{Protocol-1}                            & \multicolumn{3}{c}{Protocol-2}                            \\
                        & \begin{tabular}[c]{@{}c@{}}Avg.\\ Purity\end{tabular}       & NMI               & ARI               & \begin{tabular}[c]{@{}c@{}}Avg.\\ Purity\end{tabular}       & NMI               & ARI               \\ \midrule
MAID                    & 55.29             & 62.58             & 42.88             & 80.38             & 75.56             & 66.71             \\
Girish \textit{et al.}  & 46.14             & 49.18             & 21.52             & 62.20             & 59.60             & 38.51             \\
POSE                    & 56.53             & 55.37             & 38.15             & 76.38             & 71.38             & 61.21             \\
Li \textit{et al.}      & \underline{60.36} & \underline{64.17} & \underline{47.56} & \underline{85.40} & \underline{85.34} & \underline{77.57} \\
HTVOE           & \textbf{78.35}    & \textbf{79.83}    & \textbf{66.01}    & \textbf{92.82}    & \textbf{90.57}    & \textbf{87.15}    \\ \bottomrule
    \end{tabular}
    \caption{Performance comparison of feature clustering ($\%$).\label{tab:open-set-clustering}}
\end{table}

\textbf{Comparison with other methods in feature clustering.} The clustering capability of samples from unseen models is also significant for open-set recognition. In this experiment, we assess the performance of feature clustering, where SOTA methods achieving promising results in Table \ref{tab:open-set-1} and \ref{tab:open-set-2} are selected, including MAID, Girish \textit{et al.}, POSE and Li \textit{et al.}. 
For evaluation metrics, Average Purity, Normalized Mutual Information (NMI), and Adjusted Rand Index (ARI) are adopted to measure the proportion of correctly clustered samples, the mutual information between predicted and true labels, and chance-corrected clustering similarity, respectively. As shown in Table \ref{tab:open-set-clustering}, HTVOE achieves the best performance in all three metrics with clear margins. It should be noted that all methods obtain better results in Protocol-2. This is because the unseen models in Protocol-2 come from entirely different architectures, whose artifact patterns significantly differ from those of GANs and diffusion models seen during training, leading to more separated distributions in the feature space and clearer cluster boundaries. 

\subsection{Ablation Study}
\label{sec:ablation}

\textbf{Technical components in HTVOE.} The effectiveness of each technical component in HTVOE on Protocol-1 is shown in Table \ref{tab:ablation_technical}. Specifically, ``w/o Hierarchical Structure'' indicates that only model-level information is used in both text and image encoder, which leads to over 5\% drops in both open-set AUC and OSCR, indicating that combining architecture- and model-level information yields more discriminative features across generative models. ``w/o MDC-Adapter'' denotes that a bottleneck adapter is used, which is less effective at capturing global generation traces. ``w/o TVOG'' removes the outlier exposure module, resulting in a significant drop in the open-set AUC and OSCR. This is because textual outliers mapped into the visual feature space help the attributor better capture attribution boundaries, thus improving its generalization ability in open-set scenarios.

\begin{table}[t]
    \centering 
    \setlength{\tabcolsep}{1mm}
    \begin{tabular}{cccc}
        \bottomrule
        \multirow{2}{*}{Technique components} & Closed-Set & \multicolumn{2}{c}{Open-Set} \\ \cmidrule(r){2-2} \cmidrule(r){3-4}
        & ACC & AUC & OSCR \\ \hline
        w/o Hierarchical Structure & \textbf{99.57} & 89.75 & 89.55 \\
        w/o MDC-Adapter & 99.38 & 90.22 & 90.06 \\
        w/o TVOG & 99.32 & 86.93 & 86.85 \\
        - & 99.41 & \textbf{94.98} & \textbf{94.73} \\
        \toprule
    \end{tabular}
    \caption{Ablation study of technical components ($\%$).\label{tab:ablation_technical}}
\end{table}

\begin{figure}[t]
      \centering
      \includegraphics[width=0.47\textwidth]{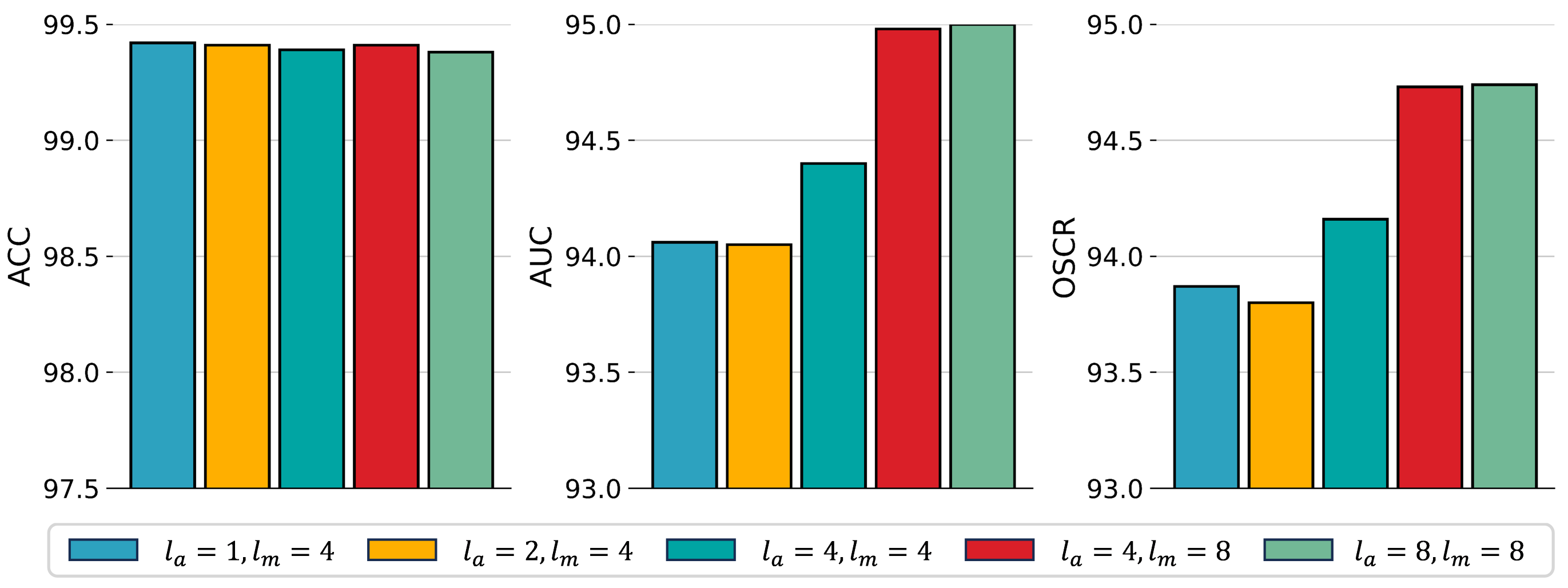}
      \caption{Ablation study for different numbers of the architecture-level and model-level unknown prompts.}
      \label{fig:num}
\end{figure}

\textbf{Different numbers of unknown prompts.} Unknown prompts are used to construct outliers via text-image mapping. To investigate the influence of the number of unknown prompts, we show results for different $l_a$ and $l_m$ in Fig. \ref{fig:num}. For closed-set ACC, excellent performance is achieved across all cases. For open-set AUC and OSCR, the attribution ability generally improves as the number of prompts increases, indicating that properly increasing unknown prompts enhances outlier diversity. However, a further increase may introduce redundant information during training.

\section{Conclusion}
In this paper, we explore the attribution dependencies between architecture-level and model-level information of generative models, as well as the advantages of leveraging outliers for the attribution task. We propose an open-set model attribution framework based on Hierarchical Text-mapped Visual Outlier Exposure (HTVOE), which includes a Unified Text-image Hierarchical Structure module to capture the hierarchical dependencies and a Text-mapped Visual Outlier Generation module to enhance the open-set recognition ability. To optimize the attribution network, a Cross-level and Cross-Modality Alignment module is designed across different attribution levels and cross-modality information. Experimental results on the dataset constructed by various generative models 
verify the superiority of our framework in both closed-set and open-set scenarios. Besides, the ablation study demonstrates the significance of different technical components and ``unknown'' prompts. In the future, it will be interesting to extend our framework based on temporal information to AI-generated video attribution.

\section*{Acknowledgments}
This work is supported by National Natural Science Foundation of China (No. 62572332).

\bibliography{aaai2027}

\end{document}


\maketitle

This supplementary document provides additional details and experiments to complement the main paper. Specifically, we first provide more details on experiments, such as data source. In terms of additional experiments and analyses, we provide the ablation on different prompt designs, the ablation on different loss functions, and the visualization results of attribution feature distributions, respectively.

\section{I. Experiment Details}

\textbf{Datasets.} To comprehensively evaluate the proposed framework in both closed-set and open-set settings, we construct a dataset consisting of real images and fake images generated by 22 publicly available generative models from different architectures. The details of these generative models are summarized in Table \ref{tab:dataset}. In addition, real images are sampled from ImageNet \cite{deng2009imagenet}.


\textbf{Implementation details.} All experiments are conducted on a device equipped with an Intel Xeon Platinum 8352V CPU (2.10GHz) and a single NVIDIA GeForce RTX 4090 GPU, and the model is implemented in PyTorch 2.1.1.

\begin{table}[t]
    \centering 
    \caption{Description of generative models in the experiments. \label{tab:dataset}}
    \setlength{\tabcolsep}{0.5mm}
    \small{
\begin{tabular}{cccc}
\toprule
                               & \textbf{Type}                        & \textbf{Models}                                                                                                                                                                  & \textbf{Source}                                                                                \\ \midrule
\multirow{6}{*}{\begin{tabular}[c]{@{}c@{}}Seen\\ Models\end{tabular}}                    & GAN                                  & \begin{tabular}[c]{@{}c@{}}ProGAN,\\ StarGAN,\\ CycleGAN,\\ BigGAN\end{tabular} & CNNSpot \cite{wang2020cnn}                                                                     \\ \cmidrule(l){2-4} 
                               & Diffusion                            & \begin{tabular}[c]{@{}c@{}}Glide,\\ ADM,\\ diffusion1.5,\\ VQDM\end{tabular}      & GenImage \cite{zhu2023genimage}                                                                \\ \midrule
\multirow{14}{*}{\begin{tabular}[c]{@{}c@{}}Unseen\\ Models\end{tabular}} & \multirow{3}{*}{GAN}                 & \begin{tabular}[c]{@{}c@{}}StyleGAN,\\ GauGAN\end{tabular}                                                                        & CNNSpot \cite{wang2020cnn}                                                                     \\ \cmidrule(l){3-4}
                               &                                      & \begin{tabular}[c]{@{}c@{}}SAGAN,\\ MMDGAN\end{tabular}                                                                    & OSMA \cite{yang2023progressive}                                                                \\ \cmidrule(l){2-4} 
                               & \multirow{3}{*}{Diffusion}           & \begin{tabular}[c]{@{}c@{}}DALLE2,\\ Midjourney,\\ diffusion1.4,\\ Wukong\end{tabular}      & GenImage \cite{zhu2023genimage}                                                                \\ \cmidrule(l){3-4}
                               &                                      & \begin{tabular}[c]{@{}c@{}}flux,\\ diffusion3.5\end{tabular}                                                                                     & \cite{tang2025towards}                                                                         \\ \cmidrule(l){2-4} 
                               & \multirow{3}{*}{\begin{tabular}[c]{@{}c@{}}Other\\ Architectures\end{tabular}} & \begin{tabular}[c]{@{}c@{}}Glow,\\ NVAE\end{tabular}                                                                                 & \cite{tang2025towards}                                                                         \\ \cmidrule(l){3-4}
                               &                                      & \begin{tabular}[c]{@{}c@{}}Infinity,\\ CCA\end{tabular}                                                                                 & \begin{tabular}[c]{@{}c@{}}Generated with officially\\ released pretrained models\end{tabular} \\ \bottomrule
\end{tabular}}
\end{table}

\begin{table}[t]
    \centering 
    \caption{Ablation study of different prompt designs ($\%$).\label{tab:prompt_design}}
    \setlength{\tabcolsep}{1mm}
    \begin{tabular}{cccc}
        \bottomrule
        \multirow{2}{*}{Prompt Design Paradigm} & Closed-Set & \multicolumn{2}{c}{Open-Set} \\ \cmidrule(r){2-2} \cmidrule(r){3-4}
        & ACC & AUC & OSCR \\ \hline
        Index-based Prompting & 99.38 & 92.36 & 92.19 \\
        Specific-prefix Prompting & 99.41 & \textbf{94.98} & \textbf{94.73} \\
        Descriptive-name Prompting & \textbf{99.66} & 93.75 & 93.63 \\
        \toprule
    \end{tabular}
\end{table}

\section{II. Ablation on Prompt Designs}

In our framework, textual information plays a supervisory role for attribution feature extraction and outlier exposure \textcolor{black}{through vision-language alignment.} Except for learnable prompts, it is also required to assign textual names (i.e., ``[CLASS]’’ in Fig. 3) for different classes. \textcolor{black}{To further explore the influence of different strategies to construct class and unknown prompt names,} we consider three different strategies to construct prompts:
(1) \textcolor{black}{Index-based Prompting, where the text names for architecture-level and model-level categories are assigned using numerical indices}. This simplest design ignores semantic or structural information. (2) \textcolor{black}{Specific-prefix Prompting, where class names are constructed by appending indices to ``architecture'' or ``model'' prefixes for corresponding categories (e.g., ``model 0'', ...).} (3) Descriptive-name Prompting, where the names of architecture- and model-level classes are assigned using descriptive names. For example, \textcolor{black}{the samples from ProGAN are represented} as ``Progressive Generative Adversarial Network''.

\begin{figure*}[t]
      \centering
      \includegraphics[width=1\textwidth]{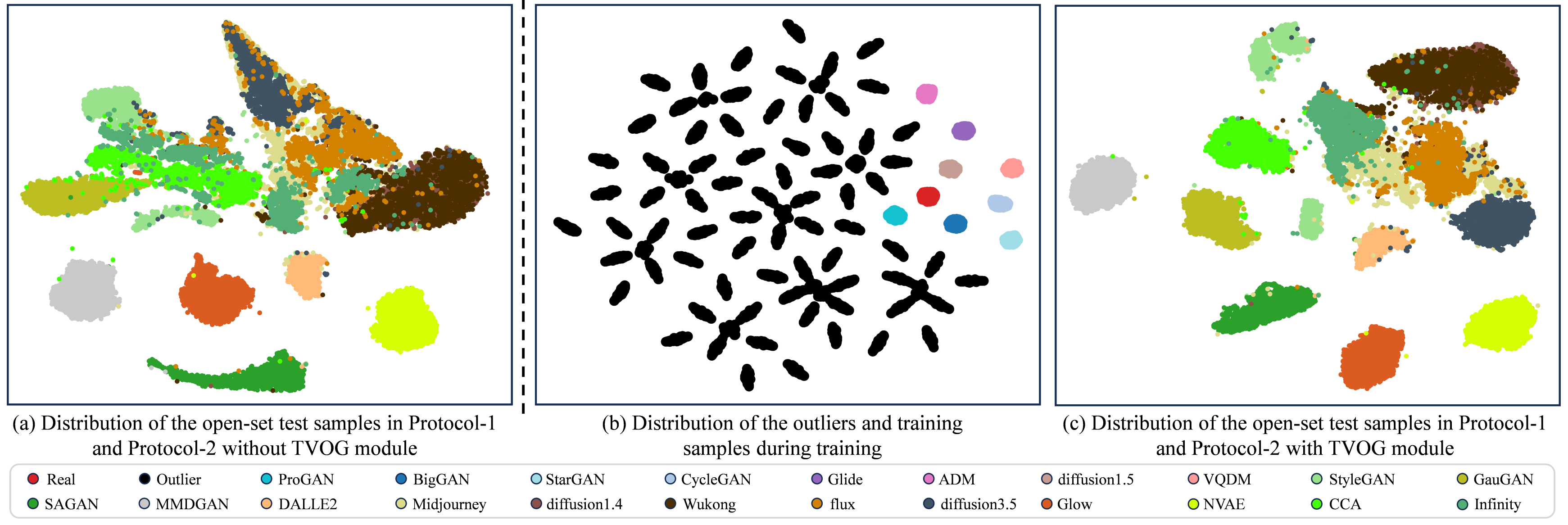}
      \caption{Visualization of attribution features under different conditions. (a) The feature distribution without using our TVOG module. (b) The feature distribution of generated outliers during training. (c) The feature distribution with our TVOG module.}
      \label{fig:visualization}
\end{figure*}

As shown in Table \ref{tab:prompt_design}, all strategies can offer a promising performance of closed-set attribution, \textcolor{black}{which infers that learnable prompts (i.e., $\{\mathbf{v}_1, \mathbf{v}_2, \ldots, \mathbf{v}_L\}$ in Eq. (2)) without category names} are already efficient to capture useful textual information. Interestingly, \textcolor{black}{while Descriptive-name Prompting offers the richest semantic cues, Specific-prefix Prompting delivers the best performance in the open-set setting. This is because detailed descriptive prompts provide a class-specific context that increases the risk of overfitting \cite{ma2023understanding}.} In contrast, concise and uniform prefixes (i.e., ``architecture'' and ``model'') encourage a more compact and consistent textual feature space, thereby improving generalization to unseen categories.

\section{III. Ablation on Loss Functions}

In our framework, in addition to the standard cross-entropy loss $\mathcal{L}_{ce}$, we design and adopt three additional loss functions: cross-level alignment loss $\mathcal{L}_{level}$, cross-modal alignment loss $\mathcal{L}_{mod}$ and outlier loss $\mathcal{L}_{out}$. To verify the contribution of each loss component, we conduct ablation experiments by selectively removing one loss term from the overall objective function. As shown in Table \ref{tab:ablation_study_loss}, $\mathcal{L}_{out}$ is the most critical component for generating textual outliers and enhancing unseen-class recognition, with its removal causing a substantial performance drop. $\mathcal{L}_{mod}$ also has a significant impact, as it aligns visual and textual representations within the shared CLIP feature space, forming the appropriate foundation for both outlier generation and the text-guided hierarchical structure. Finally, $\mathcal{L}_{level}$ exhibits a relatively minor effect, as it primarily aligns architecture-level and model-level features, due to the presence of the Conditional Network (Con-Net) in the text encoder, model-level features inherently contain architecture-level information.


\section{IV. Visualization}

In this section, to further illustrate the effectiveness of our proposed Text-mapped Visual Outlier Generation (TVOG) module, we visualize the distributions of attribution features extracted under different conditions, as shown in Fig. \ref{fig:visualization}. In Fig. \ref{fig:visualization} (a), without applying the TVOG module, samples from some advanced generation models show significant overlap, such as diffusion-based models and autoregressive models. This result indicates that the attribution network struggles to establish a clear decision boundary among open-set samples from unseen models which is only trained on closed-set features. For our TVOG module, we first present the distribution of generated outliers during training, as shown in Fig. \ref{fig:visualization} (b). It can be observed that the generated outliers (i.e. black dots) are well separated from closed-set samples, which exhibit high diversity and extensive coverage. This property allows the generated outliers to effectively enrich the attribution feature space. Finally, Fig. \ref{fig:visualization} (c) presents the feature distributions of open-set samples after applying our TVOG module. Compared with Fig. \ref{fig:visualization} (a), the attribution features in Fig. \ref{fig:visualization} (c) are more compactly clustered within the same model and more distinctly separated between different models. It should be noted that models sharing similar generative paradigms (e.g. diffusion-based and autoregressive-based models) tend to be closer, while flow-based and VAE-based models, whose generation pipelines have unique designs, are far apart from each other. In addition, it is still challenging to distinguish between diffusion1.4 and Wukong, which have nearly identical model structures. This observation is consistent with previous findings on the researches about model similarity \cite{zhu2023genimage}. In summary, the visualization further demonstrates that our TVOG module not only enhances the feature discrimination but also improves the generalization to unseen architectures.

\begin{table}[t]
    \centering 
    \caption{Ablation study of different loss functions on the protocol-1 ($\%$).\label{tab:ablation_study_loss}}
    \setlength{\tabcolsep}{1mm}
    \begin{tabular}{cccccc}
        \bottomrule
        \multirow{2}{*}{$\mathcal{L}_{level}$} & \multirow{2}{*}{$\mathcal{L}_{mod}$} & \multirow{2}{*}{$\mathcal{L}_{out}$} & Closed-Set & \multicolumn{2}{c}{Open-Set} \\ \cmidrule(r){4-4} \cmidrule(r){5-6}
        & & & ACC & AUC & OSCR \\ \hline
        & $\checkmark$ & $\checkmark$ & 99.62 & 92.50 & 92.33 \\
        $\checkmark$ &  & $\checkmark$ & 99.49 & 91.93 & 91.78 \\
        $\checkmark$ & $\checkmark$ &  & 99.32 & 86.93 & 86.85 \\
        $\checkmark$ & $\checkmark$ & $\checkmark$ & 99.41 & 94.98 & 94.73 \\
        \toprule
    \end{tabular}
\end{table}

\bibliography{aaai2027}